\documentclass[10pt,twocolumn,letterpaper]{article}

\usepackage[pagenumbers]{cvpr}

\usepackage{booktabs}
\usepackage{amssymb}

\usepackage[table]{xcolor}
\definecolor{oursblue}{RGB}{227,238,249}
\usepackage{makecell}
\usepackage{mathtools}
\usepackage{tabularx}
\usepackage{array}
\definecolor{cvprblue}{rgb}{0.21,0.49,0.74}
\usepackage[breaklinks,colorlinks,allcolors=cvprblue]{hyperref}

\def\confName{CVPR}
\def\confYear{2027}

\title{EvoTac-VLA: Unifying Interaction Foresight and Contact Dynamics Awareness for Visuotactile Manipulation}

\author{%
Leyang Wang\textsuperscript{1,2*}, Yi Wang\textsuperscript{3}, Jiahang Bai\textsuperscript{2*}, Zixuan Huang\textsuperscript{2*}, Peili Ma\textsuperscript{4}, Yongda Chen\textsuperscript{2}\\
Zhihua Hua\textsuperscript{2}, Ruitao Zhang\textsuperscript{2}, Ze Chen\textsuperscript{2}, Erjin Zhou\textsuperscript{2}, Jikai Wang\textsuperscript{1\ensuremath{\dagger}}\\[0.45em]
{\normalsize \textsuperscript{1}University of Science and Technology of China\quad \textsuperscript{2}Dexmal}\\
{\normalsize \textsuperscript{3}Beijing Institute of Technology\quad \textsuperscript{4}Shantou University}\\[0.2em]
{\small \textsuperscript{*}Work done during internships at Dexmal. \qquad \textsuperscript{\ensuremath{\dagger}}Corresponding author.}\\[0.45em]
{\small \textbf{Project page:} \href{https://diopwang.github.io/EvoTac-VLA/}{\nolinkurl{diopwang.github.io/EvoTac-VLA/}}}
}

\begin{document}
\maketitle

\begin{abstract}

Contact-rich manipulation entails the co-evolution of visual scene changes, local contact evolution, and continuous action execution within a high-dimensional Interaction Evolution Space (IES). However, existing Vision-Tactile-Language-Action (VTLA) policies rely on reactive action prediction from instantaneous observations, suffering from two critical limitations during rapid contact transitions: (1) lack of future contact anticipation to prevent trajectory drift before reactive feedback arrives, (2) absence of historical contact dynamics to disambiguate ongoing force trends from a single static tactile frame. Inspired by human sensorimotor integration, we propose EvoTac-VLA to model action generation within a unified IES. Specifically, we design the Predictive Action Expert, which embeds learnable tactile and visual foresight tokens inside the Action Expert, allowing denoising action tokens to unidirectionally read out future interaction representations under an asymmetric attention mask. To further ground action generation in historical contact dynamics, we introduce a dedicated Tac-Dynamics Understanding Expert that encodes short-term tactile history under 3D force and force-variation supervision to capture contact evolution trends. Extensive simulation and real-world evaluations demonstrate the superiority of EvoTac-VLA, which achieves average success rates of 83.50\% on UniVTAC, 70.16\% on OpenViTac, and 77.3\% across five real-world manipulation tasks, outperforming FTP-1 by 16.83, 9.50, and 25.3 percentage points.

\end{abstract}    
\section{Introduction}
\label{sec:intro}
\begin{figure*}[th]
    \centering
    \includegraphics[width=\linewidth]{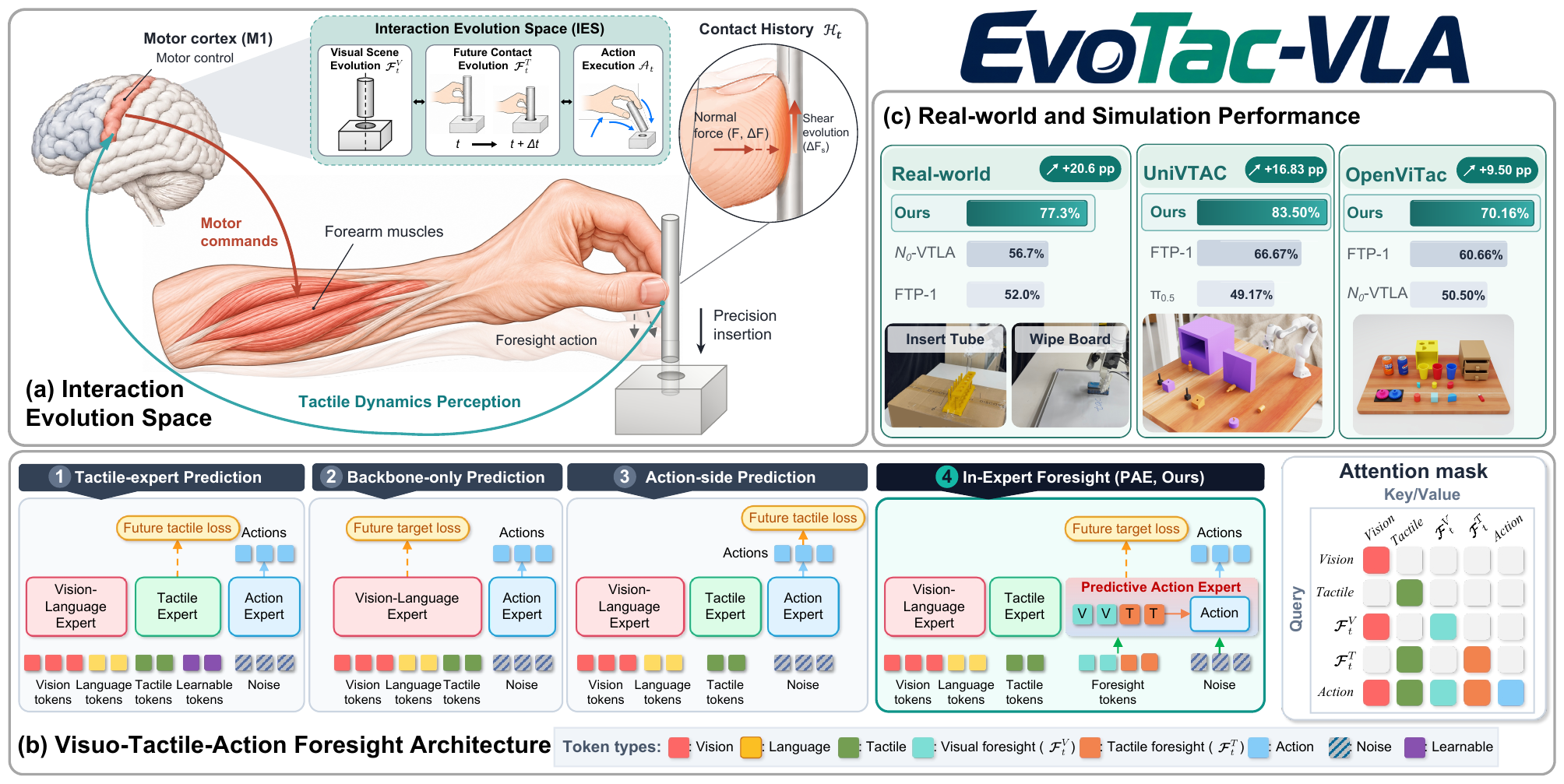}
    \caption{\textbf{(a) Sensorimotor Integration in Interaction Evolution Space.}
    Inspired by human motor cortex control, IES couples historical contact dynamics $\mathcal{H}_t$ with anticipated future evolution ($\mathcal{F}_t^V, \mathcal{F}_t^T$) to guide continuous action execution $\mathcal{A}_t$. 
    \textbf{(b) Illustration of four future-prediction paradigms.} (1) Tactile-expert prediction, (2) backbone-only prediction, (3) action-side prediction, (4) in-expert foresight.
    \textbf{(c) Real-world and simulation performance.} EvoTac-VLA consistently outperforms baselines across real-world and simulated tasks.}
    \label{fig:teaser}
\end{figure*}

Contact-rich robotic manipulation requires policies to continuously adjust their actions in response to physical interaction with the environment, where subtle local contact states cannot be reliably inferred from vision alone. Although recent Vision-Tactile-Language-Action (VTLA) models~\cite{tactilevla,ftp1} incorporate tactile sensing into VLA frameworks, their post-training remains confined to using the next action or a short future action sequence from demonstrations as the core supervision target. However, studies in cognitive science and robot learning highlight the importance of multimodal spatiotemporal information in physical manipulation~\cite{Johansson09, Flanagan06, contactworld}. Actions in physical interaction are not merely low-dimensional kinematic signals describing the actor's motion~\cite{Hommel01}, but emerge from the continuous co-evolution of the actor and the environment as a coupled system~\cite{Warren06}. We conceptualize the higher-dimensional space of this co-evolution as the \textbf{Interaction Evolution Space (IES)}, which encompasses macroscopic visual scene changes, the actor's action execution, and local contact state evolution~\cite{Flanagan06, Johansson09, Wolpert11, vtam, tacdynwam}. 
However, existing methods~\cite{tacvla, ftp1, vlatouch, omnivta} center their learning objectives solely on low-dimensional action prediction from instantaneous observations, which leads to two critical limitations during rapid contact transitions:
\textbf{(1) Lack of future contact anticipation}. During continuous action generation, predicting an action sequence without anticipating how visual and tactile states will evolve leaves the trajectory unaware of upcoming contact transitions, causing reactive corrections to arrive too late to prevent trajectory drift, jamming, or slipping~\cite{Flanagan06}; and
\textbf{(2) Absence of historical contact dynamics}. Physical contact interaction is inherently non-Markovian~\cite{Warren06, Cisek10}, where a single static tactile frame cannot capture temporal force trends such as whether contact forces are loading or unloading under similar deformations~\cite{Johansson09}.
Consequently, effectively modeling manipulation within the IES requires integrating historical contact dynamics with future visual and tactile foresight to guide action generation~\cite{Flanagan06, Wolpert11}. Historical tactile observations reveal ongoing contact trends, while current observations support anticipation of future interaction evolution.

Human sensorimotor control inspires the integration of historical contact dynamics and future interaction predictions into action generation. In the human motor system, whereas the prefrontal cortex maintains high-level task goals~\cite{Miller01}, the primary motor cortex (M1), which issues motor commands, plays a core role in modeling the IES at the execution level~\cite{Lemon08}. During motor output generation, M1 integrates real-time and historical sensory perception~\cite{Pruszynski11} while incorporating forward predictions of future states, thereby encoding upcoming contact evolution directly into action formation~\cite{Wolpert11}. Following this execution-level integration principle, we propose EvoTac-VLA, which couples dedicated historical contact dynamics modeling with in-expert future interaction foresight, enabling predictive representations to be jointly learned and utilized at the same computational level as action generation.

Specifically, we propose the \textbf{Predictive Action Expert (PAE)}, shown in Fig.~\ref{fig:teaser}(b), to explicitly model future visual and tactile evolution within the IES inside the Action Expert. During fine contact-rich manipulation, macroscopic visual changes are subtle, whereas local tactile contact variations are more pronounced. PAE therefore introduces dedicated learnable tactile and visual foresight tokens within the Action Expert. The tactile foresight tokens attend to representations from the Tactile Expert, while the visual foresight tokens attend to representations from the Vision-Language Expert, jointly learning high-dimensional representations of future interaction evolution. Meanwhile, PAE employs an asymmetric attention mask that allows denoising action tokens to directly and unidirectionally read these tactile and visual foresight representations, enabling joint fine-tuning and direct utilization of future trajectories in the IES within the Predictive Action Expert.

To model historical interaction information, we propose a dedicated \textbf{Tac-Dynamics Understanding Expert (TDUE)}, which leverages auxiliary supervision from 3D contact forces and their variations $(F, \Delta F)$ to extract contact dynamics representations from short-term tactile history. Consequently, action tokens within the PAE jointly leverage the historical contact evolution trends encoded by TDUE and the future interaction evolution representations provided by PAE to generate actions in the complete IES.

We comprehensively evaluate EvoTac-VLA on two simulation benchmarks, UniVTAC~\cite{univtac} and OpenViTac~\cite{openvitac}, as well as five real-world contact-rich tasks. Our method demonstrates strong robustness and performance in challenging scenarios requiring fine-grained contact regulation.

Our contributions are as follows:
\begin{itemize}
    \item We propose \textbf{EvoTac-VLA}, a visuotactile VLA framework that models action generation within a unified Interaction Evolution Space. Its Predictive Action Expert jointly models visuotactile foresight and action denoising, steering trajectory generation via unidirectional readout.

    \item We introduce the Tac-Dynamics Understanding Expert, which encodes tactile history with force-related auxiliary supervision to capture contact dynamics information.

    \item We demonstrate the effectiveness of EvoTac-VLA on two benchmarks and five real-world manipulation tasks, achieving average success rates of 83.50\% on UniVTAC, 70.16\% on OpenViTac, and 77.3\% on real-world tasks.
\end{itemize}
\section{Related Work}
\noindent\textbf{Vision--Tactile--Language--Action Models.}
Tactile sensing complements vision with local contact information for contact-rich manipulation. Prior work integrates touch into manipulation policies~\cite{3dvitac,rdp} and language-conditioned control~\cite{tactilevla,vlatouch,omnivtla,tacvla,tafvla}. Recent advances further explore transferable tactile representations~\cite{sparsh,Anytouch2,lingbottouch} and tactile policy pretraining on robot or human manipulation data~\cite{ftp1,n0vtla,ttp}. However, these policies remain largely reactive to current observations, whereas our framework jointly models historical contact dynamics and future visuotactile foresight within a unified IES.

\textbf{Predictive Tactile Learning for Manipulation.}
Future sensory prediction provides a means to model contact evolution and inform manipulation. Prior work explores predictive representation learning and visuo-tactile world modeling~\cite{vitacformer,vtam,omnivta,n0twam,tacdynwam,contactworld}, while other approaches explicitly supply predicted tactile information to downstream policies~\cite{tacforesight,n0vtla}. Beyond prediction targets, existing methods differ in where prediction is performed and how predictive information reaches action generation, which can be categorized into three methods in Fig.~\ref{fig:teaser}(b).
\textbf{(1) Tactile-expert prediction}, exemplified by SimpleTouch~\cite{simpletouch}, confines future prediction to the tactile expert, isolating foresight tokens from the Action Expert's transformation space.
\textbf{(2) Backbone-only prediction}, represented by $\tau$~\cite{tau26} and TacWAM~\cite{tacwam}, uses future supervision only to regularize backbone features without Action Expert readout.
\textbf{(3) Action-side prediction}, exemplified by LTP~\cite{ltp}, regresses future targets directly from noisy action tokens, inducing conflict between stochastic action denoising and deterministic future prediction.
To address these limitations, our PAE introduces an in-expert foresight paradigm that decouples prediction from denoising noise within the PAE.

\textbf{Tactile History Modeling.}
Tactile history provides temporal context for contact-rich manipulation. Prior work encodes or compresses tactile histories for VLA control~\cite{tactilevla,openvitac,tacmamba}, while TaF-VLA~\cite{tafvla} combines temporal encoding with static tactile--force alignment and TacForcing~\cite{tacforcing} leverages execution-time tactile feedback for reactive adaptation. Unlike these approaches, our TDUE models short-term tactile history in a dedicated expert supervised by both 3D forces and their variations $(F, \Delta F)$, complementing PAE's foresight to guide action generation.
\section{Methods}
\label{sec:formatting}

\begin{figure*}[t]
    \centering
    \includegraphics[width=\linewidth]{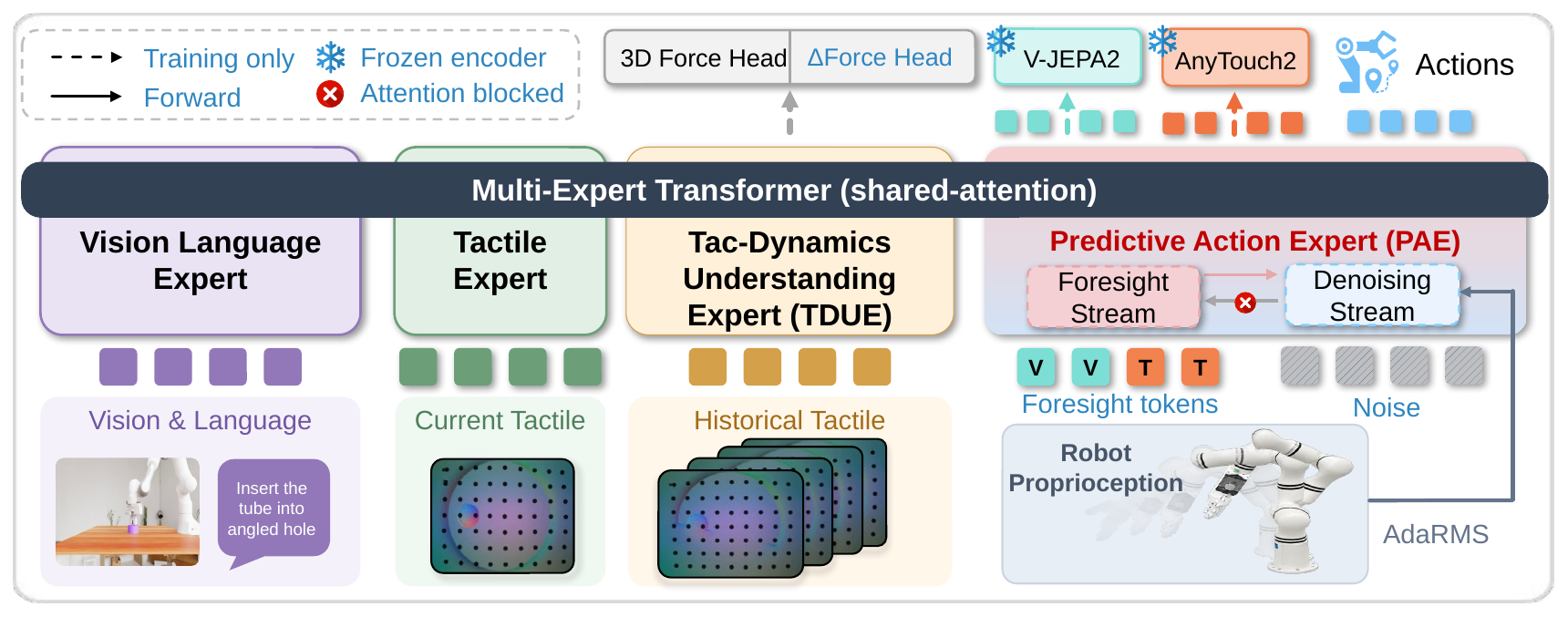}
    \caption{\textbf{Overview of EvoTac-VLA.} Four experts interact through joint attention to integrate current multimodal observations, historical contact dynamics, and future interaction predictions for action generation. TDUE encodes tactile history with auxiliary supervision from 3D contact forces and their temporal variations. PAE introduces visual and tactile foresight tokens that action tokens can attend to during denoising, while blocking attention in the reverse direction. Frozen V-JEPA2 and AnyTouch2 encoders provide visual and tactile supervision targets, respectively. Dashed arrows indicate training-only paths, and snowflakes denote frozen encoders.}
    \label{fig:pipeline}
\end{figure*}

\subsection{Formulation in the Interaction Evolution Space}
\label{sec:overview}
Rather than learning a purely reactive policy from instantaneous observations $O_t = \{V_t, T_t, S_t, L\}$, we formulate visuotactile manipulation within the Interaction Evolution Space (IES), where continuous action generation is jointly guided by ongoing contact dynamics and anticipated future interaction states. At timestep $t$, given current observations $O_t$ and short-term tactile history $H_t = \{T_{t-\delta_i}\}_{i=1}^K$, reactive policies struggle with two distinct temporal ambiguities: static deformation ambiguity at the current contact boundary, and blindness to upcoming contact transitions.

To address these limitations, we model temporal evolution through two complementary streams that converge at the action execution level:

\begin{equation}
\begin{aligned}
\mathcal{H}_t^{\mathrm{dyn}} &= f_{\mathrm{TDUE}}(\mathcal{H}_t), \quad \mathcal{F}_t = f_{\mathrm{PAE}}(\mathcal{O}_t), \\
\mathcal{A}_t &\sim p_\theta\big(\mathcal{A}_t \mid \mathcal{O}_t, \mathcal{F}_t, \mathcal{H}_t^{\mathrm{dyn}}\big).
\end{aligned}
\label{eq:ies_factorization}
\end{equation}
Here, $H_t^{\mathrm{dyn}}$ encodes short-term force evolution trends from $H_t$ to disambiguate whether contact forces at timestep $t$ are loading, maintained, or unloading, while $F_t = (F_t^V, F_t^T)$ anticipates multi-step future visual and tactile target representations from the current observation $O_t$. Conditioning action denoising $p_\theta(A_t \mid O_t, F_t, H_t^{\mathrm{dyn}})$ on both representations equips the policy with ongoing force-trend awareness $H_t^{\mathrm{dyn}}$ alongside forward interaction foresight $F_t$.

As shown in Fig.~\ref{fig:pipeline}, built upon the multi-expert architecture~\cite{ftp1}, EvoTac-VLA instantiates Eq.~\eqref{eq:ies_factorization} via $L$ layers of shared cross-expert attention across: 
(1) a Vision-Language Expert encoding $V_t$ and $L$ into semantic-spatial tokens; 
(2) a Tactile Expert capturing instantaneous contact geometry from $T_t$; 
(3) a Tac-Dynamics Understanding Expert (Sec.~\ref{sec:tdue}) implementing $f_{\mathrm{TDUE}}(\mathcal{H}_t)$ under 3D force supervision $(F, \Delta F)$ to extract historical contact trends $\mathcal{H}_t^{\mathrm{dyn}}$; and 
(4) a Predictive Action Expert (Sec.~\ref{sec:pae}) that couples the foresight stream $f_{\mathrm{PAE}}(\mathcal{O}_t)$ with action generation within a single expert, evolving visual and tactile foresight representations $\mathcal{F}_t$ internally to steer flow-matching action denoising under an asymmetric attention mask.

\subsection{Predictive Action Expert}
\label{sec:pae}
To incorporate future interaction information directly into action generation, the Predictive Action Expert (PAE) embeds dedicated visual and tactile foresight tokens internally. Unlike placing foresight tokens in external perception experts or regressing future targets directly from noisy action features, PAE concatenates learnable visual and tactile foresight token embeddings $E^V$ and $E^T$ with noisy action tokens $Z_{t,\tau}^a$ (at flow-matching step $\tau$) to form the initial layer-$0$ sequence:

\begin{equation}
Z_{\mathrm{PAE}}^{(0)} = [E^V \,;\, E^T \,;\, Z_{t,\tau}^a].
\label{eq:pae_input}
\end{equation}
Visual and tactile foresight tokens attend to representations from the Vision-Language Expert and the Tactile Expert, respectively, evolving across the $L$ layers into $\mathcal{F}_t = (\mathcal{F}_t^V, \mathcal{F}_t^T)$. Meanwhile, PAE restricts attention between foresight and action tokens to a single direction, allowing $Z_{t,\tau}^a$ to attend to the foresight stream while preventing the reverse. This in-expert decoupling allows $\mathcal{F}_t$ to co-evolve with action trajectories within the Action Expert's transformation space while preventing stochastic denoising noise in $Z_{t,\tau}^a$ from contaminating future predictions.

For future prediction across $N$ intervals, interval-conditioned queries cross-attend to the evolved foresight states $\mathcal{F}_t^m$ ($m \in \{V, T\}$) to decode future representations $\{\hat{Z}_k^m\}_{k=1}^{N}$. Supervision targets $\{Z_k^{m,*}\}_{k=1}^{N}$ are extracted from ground-truth observations associated with interval $k$ using frozen modality-specific encoders: V-JEPA2~\cite{vjepa2} for vision and AnyTouch2~\cite{Anytouch2} for touch. Future observations are used only for training supervision and are not required at inference. We supervise future visual and tactile predictions using a mean squared error (MSE) loss as
\begin{equation}
\begin{aligned}
\mathcal{L}_{\mathrm{future}}
&= \lambda_V \mathcal{L}_V + \lambda_T \mathcal{L}_T,\\
\mathcal{L}_m
&= \frac{1}{N}\sum_{k=1}^{N}
\mathrm{MSE}\!\left(\hat{Z}_k^m, Z_k^{m,*}\right),
\end{aligned}
\label{eq:future_loss}
\end{equation}
where $\lambda_V$ and $\lambda_T$ weight the two losses.

\subsection{Tac-Dynamics Understanding Expert}
\label{sec:tdue}
Unlike directly feeding historical tactile frames into the current-frame Tactile Expert~\cite{trex}, TDUE maintains a dedicated temporal stream to extract $\mathcal{H}_t^{\mathrm{dyn}}$ from the tactile history $\mathcal{H}_t$ without interfering with instantaneous contact encoding. Specifically, each historical frame $T_{t-\delta_i} \in \mathcal{H}_t$ is encoded by the tactile encoder $E_T$, augmented with a learnable temporal embedding $e_i$, and processed through bidirectional self-attention within TDUE:
\begin{equation}
    \mathcal{H}_t^{\mathrm{dyn}} = \mathrm{TDUE}_{\phi}\left(\left[E_T(T_{t-\delta_i})+e_i\right]_{i=1}^{K}\right),
    \label{eq:tdue_encoding}
\end{equation}
which is then exposed to denoising action tokens in PAE via shared cross-expert attention.

To ground $\mathcal{H}_t^{\mathrm{dyn}}$ in physical contact dynamics, we attach two auxiliary prediction heads during training to estimate 3D contact forces $\hat{f}_i$ and their temporal variations $\widehat{\Delta f}_i$ against ground-truth forces $f_i^*$ at each historical frame $i$ using Smooth L1 losses:
\begin{equation}
\begin{aligned}
    \mathcal{L}_{F}
    &= \frac{1}{K}\sum_{i=1}^{K}
    \operatorname{SmoothL1}\!\left(\hat{f}_i, f_i^*\right),\\
    \mathcal{L}_{\Delta F}
    &= \frac{1}{K-1}\sum_{i=1}^{K-1}
    \operatorname{SmoothL1}\!\left(
    \widehat{\Delta f}_i, f_{i+1}^*-f_i^*
    \right).
\end{aligned}
\label{eq:force_losses}
\end{equation}
The auxiliary objective combines both terms as
\begin{equation}
    \mathcal{L}_{\mathrm{TDUE}}
    = \lambda_F\mathcal{L}_F
    + \lambda_{\Delta F}\mathcal{L}_{\Delta F},
    \label{eq:tdue_loss}
\end{equation}
where $\lambda_F$ and $\lambda_{\Delta F}$ are balancing weights. During inference, both auxiliary heads are discarded, enabling TDUE to provide contact dynamics representations $\mathcal{H}_t^{\mathrm{dyn}}$ without requiring force sensors.

During downstream policy fine-tuning, all experts are optimized end-to-end under the joint training objective:
\begin{equation}
\label{eq:total_loss}
\mathcal{L}_{\mathrm{total}} = \mathcal{L}_{\mathrm{action}} + \lambda_V \mathcal{L}_V + \lambda_T \mathcal{L}_T + \lambda_F \mathcal{L}_F + \lambda_{\Delta F} \mathcal{L}_{\Delta F}.
\end{equation}


\section{Experiments}
\label{sec:experiments}
\subsection{Experimental Setup}
\label{sec:experimental_setup}

\begin{table*}[t]
    \centering
    \caption{Success rates (\%) of different methods on UniVTAC manipulation tasks.}
    \label{tab:main_results}
    \resizebox{\textwidth}{!}{
    \begin{tabular}{
    @{}
    >{\columncolor{white}[0pt][\tabcolsep]}l
    *{7}{c}
    >{\columncolor{white}[\tabcolsep][0pt]}c
    @{}
}
        \toprule
        \textbf{Method} &
        \textbf{Lift Bottle} &
        \textbf{Pull-out Key} &
        \textbf{Lift Can} &
        \textbf{Put Bottle} &
        \textbf{Insert Hole} &
        \textbf{Insert Tube} &
        \textbf{Avg.} &
        \textbf{Avg. w/o Lift} \\
        \midrule
        VITaL~\cite{george2025vital}
        & 72 & 47 & 8 & 32 & 25 & 34 & 36.33 & 34.50 \\

        UniVTAC-ACT~\cite{univtac}
        & 71 & 46 & 29 & 31 & 25 & 56 & 43.00 & 39.50 \\

        $\pi_{0.5}$~\cite{pi05}
        & 97 & 38 & \textbf{72} & 16 & 31 & 41 & 49.17 & 31.50 \\

        Tactile-VLA~\cite{tactilevla}
        & 97 & 32 & 15 & 10 & 41 & 56 & 41.83 & 34.75 \\

        TacForcing~\cite{tacforcing}
        & 90 & 48 & 63 & 43 & 69 & 79 & 65.33 & 59.75 \\

        $TF^2$-Steering \cite{tf-steering}
        & \underline{98} & 34 & 60 & 44 & \textbf{94} & 80 & 68.33 & 63.00 \\

        SimpleTouch~\cite{simpletouch}
        & \textbf{100} & \underline{62} & 68 & \underline{50} & 58 & \underline{88} & \underline{71.00} & \underline{64.50} \\

        FTP-1~\cite{ftp1}
        & 97 & 48 & 65 & 47 & 64 & 79 & 66.67 & 59.50 \\
        \midrule
        \rowcolor{oursblue}
        \textbf{Ours}
        & \textbf{100} & \textbf{95} & \underline{69}
        & \textbf{57} & \underline{91} & \textbf{89}
        & \textbf{83.50} & \textbf{83.00} \\
        \bottomrule
    \end{tabular}
    }
\end{table*}

\begin{table*}[!t]
    \centering
    \caption{Success rates (\%) of different methods on eight OpenViTac manipulation tasks.}
    \label{tab:openvitac_results}
    \resizebox{\textwidth}{!}{
    \begin{tabular}{
    @{}
    >{\columncolor{white}[0pt][\tabcolsep]}l
    *{8}{c}
    >{\columncolor{white}[\tabcolsep][0pt]}c
    @{}
}
        \toprule
        \textbf{Method} &
        \shortstack{\textbf{Weight}\\\textbf{Classification}} &
        \shortstack{\textbf{Hardness}\\\textbf{Classification}} &
        \shortstack{\textbf{Roughness}\\\textbf{Classification}} &
        \shortstack{\textbf{Gear}\\\textbf{Assembly}} &
        \shortstack{\textbf{Pull}\\\textbf{Drawer}} &
        \shortstack{\textbf{Insert}\\\textbf{USB}} &
        \shortstack{\textbf{Insert}\\\textbf{Block v1}} &
        \shortstack{\textbf{Insert}\\\textbf{Block v2}} &
        \textbf{Avg.} \\
        \midrule
        $\pi_{0.5}$~\cite{pi05}
        & 53 & 60 & 64 & 87 & \underline{99}
        & 14 & 9 & \underline{9.3}
        & 49.41 \\

        FastWAM~\cite{fastwam}
        & 49 & 84 & \underline{67} & 51 & 88
        & 6 & 0 & 0
        & 43.13 \\

        Lingbot-VA~\cite{lingbot-va}
        & 50 & 44 & 39 & 59 & 15
        & 2 & 2 & 6.0
        & 27.13 \\

        $N_0$-TWAM~\cite{n0twam}
        & 85 & 52 & \textbf{100} & 73 & \textbf{100}
        & 8 & \underline{12} & 7
        & 54.63 \\

        $N_0$-VTLA~\cite{n0vtla}
        & 52 & 97 & \textbf{100}& 51 & 87
        & 17 & 0 & 0
        & 50.50 \\

        OpenVTLA~\cite{openvitac}
        & \underline{89} & \underline{99} & \textbf{100}
        & \underline{91} & \underline{99}
        & \underline{27} & 11 & 8
        & \underline{65.50} \\

        FTP-1~\cite{ftp1}   
        & 61 & \textbf{100} & \textbf{100} & 83 & 94
        & \underline{27} & \underline{12} & 8.3
        & 60.66 \\

        \midrule
        \rowcolor{oursblue}
        \textbf{Ours}
        & \textbf{90} & \textbf{100} & \textbf{100}
        & \textbf{93} & 97
        & \textbf{42} & \textbf{19} & \textbf{20.3}
        & \textbf{70.16} \\
        \bottomrule
    \end{tabular}
    }
\end{table*}

\noindent\textbf{Tasks and benchmarks.}
For simulation evaluation, we follow the setup of FTP-1 on the UniVTAC~\cite{univtac} and OpenViTac~\cite{openvitac} benchmarks using simulated GelSight Mini sensors. We use the official training sets and compare our method with baselines under a single-task training protocol. For UniVTAC, we report both the overall average success rate
(\textit{Avg.}) and the average excluding Lift Bottle and Lift Can
(\textit{Avg.\ w/o Lift}). The latter separately assesses performance
on non-lifting tasks involving insertion, extraction, and placement,
complementing the overall metric. For real-world evaluation, we conduct five manipulation tasks on a 6-DoF RealMan RM65-B manipulator equipped with Xense G1-WS sensors, using 50 demonstration episodes per task for training. We restrict visual input to the wrist camera to limit reliance on global visual context. Ablation studies are primarily conducted on the UniVTAC benchmark.

\noindent\textbf{Baselines and evaluation protocol.}
We compare EvoTac-VLA against vision-only and existing visuotactile policies. EvoTac-VLA is initialized from the pretrained FTP-1 model. On UniVTAC, we report public baseline results where each method maintains a unified inference setting across all tasks, while following the original benchmark settings on OpenViTac. We conduct 100 evaluation episodes per task in simulation, except for Insert Block v2 in OpenViTac, which is evaluated over 300 episodes. For real-world evaluation, we conduct 30 trials per task. Initial positions are randomly perturbed in both settings, and use success rate as the primary metric.

\subsection{Main Results}
\label{sec:main_results}

\noindent\textbf{Results in simulation.}
As shown in Table~\ref{tab:main_results}, EvoTac-VLA achieves an average success rate of 83.50\% across all six tasks and 83.00\% on the non-lifting subset, outperforming FTP-1 by 16.83 and 23.50 percentage points (pp). It surpasses FTP-1 by 47 percentage points on the Pull-out Key task and 27 percentage points on the Insert Hole task. On OpenViTac in Table~\ref{tab:openvitac_results}, EvoTac-VLA achieves an average success rate of 70.16\%, outperforming OpenVTLA and FTP-1 by 4.66 and 9.50 percentage points. It also achieves the highest success rates across all three insertion tasks, indicating improved performance in precision manipulation.

\begin{table}[t]
    \centering
    \caption{Success rates (\%) on five real-world manipulation tasks.}
    \label{tab:real_world_results}
    \footnotesize
    \setlength{\tabcolsep}{2pt}
    \renewcommand{\arraystretch}{1}
    \renewcommand{\tabularxcolumn}[1]{m{#1}}

    \begin{tabularx}{\linewidth}{
    @{}
    >{\columncolor{white}[0pt][\tabcolsep]}l
    *{5}{>{\centering\arraybackslash}X}
    >{\columncolor{white}[\tabcolsep][0pt]}c
    @{}
}
        \toprule
        \multicolumn{1}{c}{\textbf{Method}}
        & \shortstack{\textbf{Lift}\\\textbf{Bottle}}
        & \shortstack{\textbf{Wipe}\\\textbf{Board}}
        & \shortstack{\textbf{Toaster}\\\textbf{Button}}
        & \shortstack{\textbf{Grasp}\\\textbf{Chip}}
        & \shortstack{\textbf{Insert}\\\textbf{Tube}}
        & \textbf{Avg.} \\
        \midrule
        ACT~\cite{act}
        & 3.3 & 0.0 & 3.3 & 6.7 & 6.7 & 4.0 \\
        $\pi_{0.5}$~\cite{pi05}
        & 50.0 & 30.0 & 76.7 & \underline{40.0} & 50.0 & 49.3 \\
        DreamTacVLA~\cite{dreamtacvla}
        & 40.0 & 23.3 & 43.3 & 16.7 & 56.7 & 36.0 \\
        SimpleTouch~\cite{simpletouch}
        & 63.3 & 30.0 & 66.7 & 26.7 & 50.0 & 47.3 \\
        $N_0$-VTLA~\cite{n0vtla}
        & \underline{66.7} & \underline{70.0} & 60.0 & 23.3 & \underline{63.3} & \underline{56.7} \\
        FTP-1~\cite{ftp1}
        & 46.7 & 33.3 & \underline{83.3} & 33.3 & \underline{63.3} & 52.0 \\
        \midrule
        \rowcolor{oursblue}
        \textbf{Ours}
        & \textbf{76.7}
        & \textbf{86.7}
        & \textbf{100.0}
        & \textbf{50.0}
        & \textbf{73.3}
        & \textbf{77.3} \\
        \bottomrule
    \end{tabularx}
\end{table}

\noindent\textbf{Real-world results.}
As shown in Table~\ref{tab:real_world_results}, EvoTac-VLA achieves an average success rate of 77.3\% across all five real-world tasks, outperforming the base policy FTP-1 by 25.3 percentage points as well as existing future-prediction methods including DreamTacVLA~\cite{dreamtacvla} (+41.3 pp), SimpleTouch~\cite{simpletouch} (+30.0 pp), and $N_0$-VTLA~\cite{n0vtla} (+20.6 pp). The improvements are particularly pronounced on Wipe Board and Grasp Chip, where EvoTac-VLA outperforms FTP-1 by 53.3 pp and 16.7 pp, underscoring its robustness across diverse real-world manipulation scenarios.

\begin{table}[h]
    \centering
    \caption{Component ablations on UniVTAC.}
    \label{tab:component_ablation}
    \small
    \setlength{\tabcolsep}{3pt}
    \renewcommand{\arraystretch}{1}
    \begin{tabular}{lcccc}
        \toprule
        Variant & PAE & TDUE & Avg. & Avg. w/o Lift \\
        \midrule
        Ours w/o TDUE
        & $\checkmark$ & & 70.83 & 68.50 \\
        Ours w/o PAE
        & & $\checkmark$ & 72.67 & 71.25 \\
        \rowcolor{oursblue}
        \textbf{Full (ours)}
        & $\checkmark$ & $\checkmark$
        & \textbf{83.50} & \textbf{83.00} \\
        \bottomrule
    \end{tabular}
\end{table}

As shown in Table~\ref{tab:component_ablation}, we conduct both component-level and information-level ablations on UniVTAC, with all variants trained end-to-end using full fine-tuning. Removing PAE or TDUE reduces the average success rate from 83.50\% to 72.67\% and 70.83\%. On non-lifting tasks, the average success rate decreases from 83.00\% to 71.25\% and 68.50\%. These results demonstrate the individual contributions of both components to manipulation performance.

\begin{table}[ht]
    \centering
    \caption{Comparison of visuotactile foresight methods.}
    \label{tab:pae_token_placement}
    \small
    \setlength{\tabcolsep}{5pt}
    \renewcommand{\arraystretch}{1}
    \begin{tabular}{
    @{}
    >{\columncolor{white}[0pt][\tabcolsep]}l
    c
    >{\columncolor{white}[\tabcolsep][0pt]}c
    @{}
}
        \toprule
        Foresight paradigm & Avg. & Avg. w/o Lift \\
        \midrule
        Tactile-expert prediction & 75.67 & 74.75 \\
        Backbone-only prediction & 73.83 & 75.50 \\
        Action-side prediction & 75.17 & 77.75 \\
        \rowcolor{oursblue}
        \textbf{In-expert foresight (PAE, ours)} & \textbf{83.50} & \textbf{83.00}\\
        \bottomrule
    \end{tabular}
\end{table}

\noindent\textbf{Paradigm comparison of foresight integration.}
We compare the four foresight paradigms from Fig.~\ref{fig:teaser}(b) in Table~\ref{tab:pae_token_placement}: (i) placing learnable foresight tokens inside the Tactile Expert (tactile-expert prediction), (ii) applying future supervision to backbone representations without exposing prediction outputs to the Action Expert (backbone-only prediction), (iii) regressing future targets directly from intermediate action tokens inside the Action Expert (action-side prediction), and (iv) our PAE, which embeds dedicated foresight tokens within the Action Expert (in-expert foresight). PAE improves the overall average success rate by 7.83, 9.67, and 8.33~pp over the three alternatives, respectively, with corresponding gains of 8.25, 7.50, and 5.25~pp on the contact-intensive non-lifting subset. Notably, PAE outperforms tactile-expert prediction under identical inference parameters and FLOPs, confirming the benefit of co-evolving foresight tokens inside the Action Expert, while its gains over backbone-only and action-side prediction show that dedicated foresight tokens are essential to condition actions without denoising gradient conflict.

To distinguish the benefits of temporal information from those of additional model capacity, we retain the full architecture and replace either PAE's future targets with current-frame representations or TDUE's history with repeated current tactile inputs. Both substitutions substantially reduce success rates in Table~\ref{tab:information_ablation}, supporting the importance of future supervision and historical contact information beyond model capacity alone.

\begin{table}[h]
    \centering
    \caption{Information ablations with the full architecture
    retained on UniVTAC.}
    \label{tab:information_ablation}
    \small
    \setlength{\tabcolsep}{3pt}
    \renewcommand{\arraystretch}{1}
    \begin{tabular}{lcc}
        \toprule
        Variant & Avg. & Avg. w/o Lift \\
        \midrule
        Current-Frame as future supervision & 74.67 & 75.50 \\
        Current-Frame as history input & 68.67 & 65.75 \\
        \rowcolor{oursblue}
        \textbf{Full (ours)}
        & \textbf{83.50} & \textbf{83.00} \\
        \bottomrule
    \end{tabular}
\end{table}

\subsection{How Does In-Expert Foresight Steer Action Denoising?}
\label{sec:pae_analysis}

\begin{table}[ht]
    \centering
    \caption{Ablation on future supervision and attention direction between action and foresight tokens in PAE on UniVTAC.}
    \label{tab:pae_supervision_access}
    \small
    \setlength{\tabcolsep}{1pt}
    \renewcommand{\arraystretch}{1}
    \begin{tabular}{@{}cccccc@{}}
        \toprule
        \makecell[c]{Variant} & \makecell[c]{Future\\loss} & \makecell[c]{Action attends\\foresight} & \makecell[c]{Foresight\\attends action} & \makecell[c]{Avg.} & \makecell[c]{Avg. w/o\\Lift} \\
        \midrule
        A & $\checkmark$ &       &       & 72.17 & 68.25 \\
        B &   & $\checkmark$ &   & 76.33 & 77.50 \\
        C & $\checkmark$  & & $\checkmark$ & 72.00 & 74.75 \\
        D & $\checkmark$ & $\checkmark$ & $\checkmark$ & 75.33 & 76.00 \\
        \rowcolor{oursblue}
        \textbf{Full (ours)} & $\checkmark$ & $\checkmark$ &   & \textbf{83.50} & \textbf{83.00} \\
        \bottomrule
    \end{tabular}
\end{table}

\noindent\textbf{Why is unidirectional foresight readout essential?}
As shown in Table~\ref{tab:pae_supervision_access}, removing future supervision (Variant B) reduces the overall success rate by 7.17 pp, confirming that the performance gains stem from explicit future sensory grounding rather than merely increasing PAE token capacity. Second, preventing action tokens from reading the supervised foresight tokens (Variant A) lowers performance by 11.33 pp, proving that foresight representations must participate in generation as conditioning context rather than merely serving as an auxiliary regularizer for PAE. Most importantly, the information flow between foresight and action tokens must be strictly unidirectional. Allowing foresight tokens to attend back to action tokens drops performance to 75.33\% under bidirectional attention (Variant D) and to 72.00\% under reverse-only attention (Variant C). During training, allowing foresight tokens to attend back to action tokens not only introduces interference from stochastic denoising noise, but also causes shortcut leakage of ground-truth future actions, undermining the ability of foresight representations to predict the future independently from current observations.

\begin{figure}[t]
    \centering
    \includegraphics[width=\linewidth]{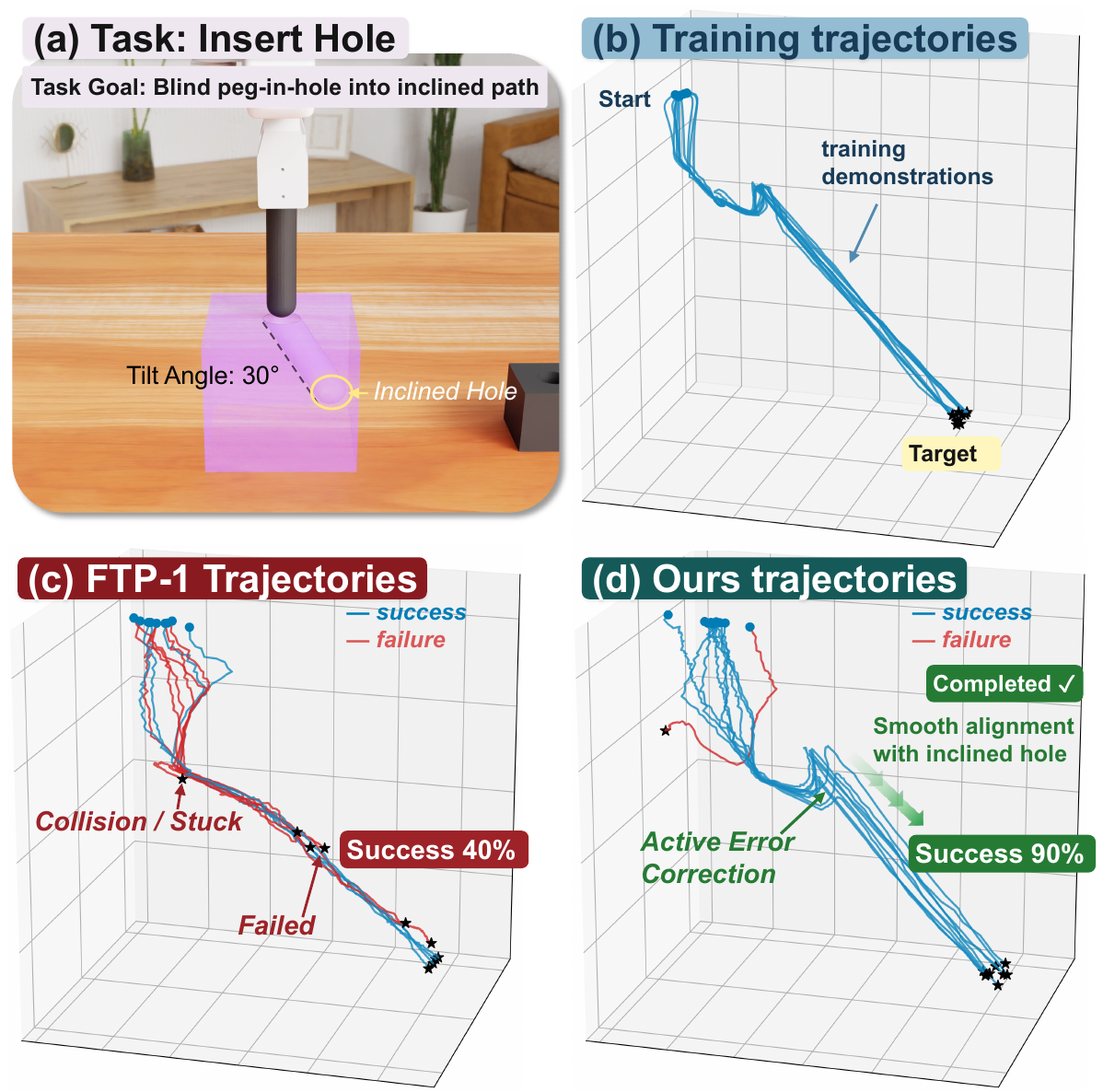}
    \caption{3D trajectories on Insert Hole across 10 random seeds. (a) Task scene. (b) Demonstration trajectories. (c--d) FTP-1 and EvoTac-VLA rollouts evaluated using the same 10 random seeds.}
    \label{fig:insert_hole_traj}
\end{figure}

\begin{table}[t]
    \centering
    \caption{Effect of foresight modalities on UniVTAC.}
    \label{tab:foresight_modalities}
    \small
    \setlength{\tabcolsep}{3pt}
    \renewcommand{\arraystretch}{1}
    \begin{tabular}{
    @{}
    >{\columncolor{white}[0pt][\tabcolsep]}c
    *{3}{c}
    >{\columncolor{white}[\tabcolsep][0pt]}c
    @{}
}
        \toprule
        \makecell{Foresight configuration} & \makecell{Visual} & \makecell{Tactile} & \makecell{Avg.} & \makecell{Avg. w/o Lift} \\
        \midrule
        Visual only      & $\checkmark$ &     & 69.83 & 73.50 \\
        Tactile only     &     & $\checkmark$ & 78.17 & 78.00 \\
        \rowcolor{oursblue}
        \textbf{Full (ours) }     & $\checkmark$ & $\checkmark$ & \textbf{83.50} & \textbf{83.00} \\
        \bottomrule
    \end{tabular}
\end{table}

\noindent\textbf{Effectiveness of tactile and visual foresight in contact-rich manipulation.}
As shown in Table~\ref{tab:foresight_modalities}, tactile foresight alone outperforms visual foresight by 8.33 pp. Because contact-rich manipulation is governed by fine-grained physical interactions at the gripper--object interface, future contact states evolve more rapidly and discriminatively in the tactile modality than in macroscopic camera views. Tactile foresight thus serves as a direct physical signal for anticipating impending contact constraints. Combined with visual foresight, which captures broader spatial context, the full model further improves performance to 83.50\% by modeling complete visuotactile co-evolution in the unified IES.

Fig.~\ref{fig:insert_hole_traj} visualizes 3D rollout trajectories across 10 random seeds on the Insert Hole task, which requires blind peg insertion into a $30^\circ$ inclined hole. When transitioning from vertical descent to angled axial insertion upon initial contact at the hole entrance, the reactive baseline FTP-1 fails to anticipate upcoming wall resistance; its reactive adjustments arrive too late, resulting in trajectory drift and premature jamming along the inclined channel. In contrast, by conditioning action denoising on PAE's future visuotactile foresight, EvoTac-VLA anticipates impending contact constraints upon initial touch, executing active error correction at the entrance and maintaining smooth alignment along the $30^\circ$ hole axis to complete insertion without getting stuck.

\begin{figure}[h]
    \centering
    \includegraphics[width=\linewidth]{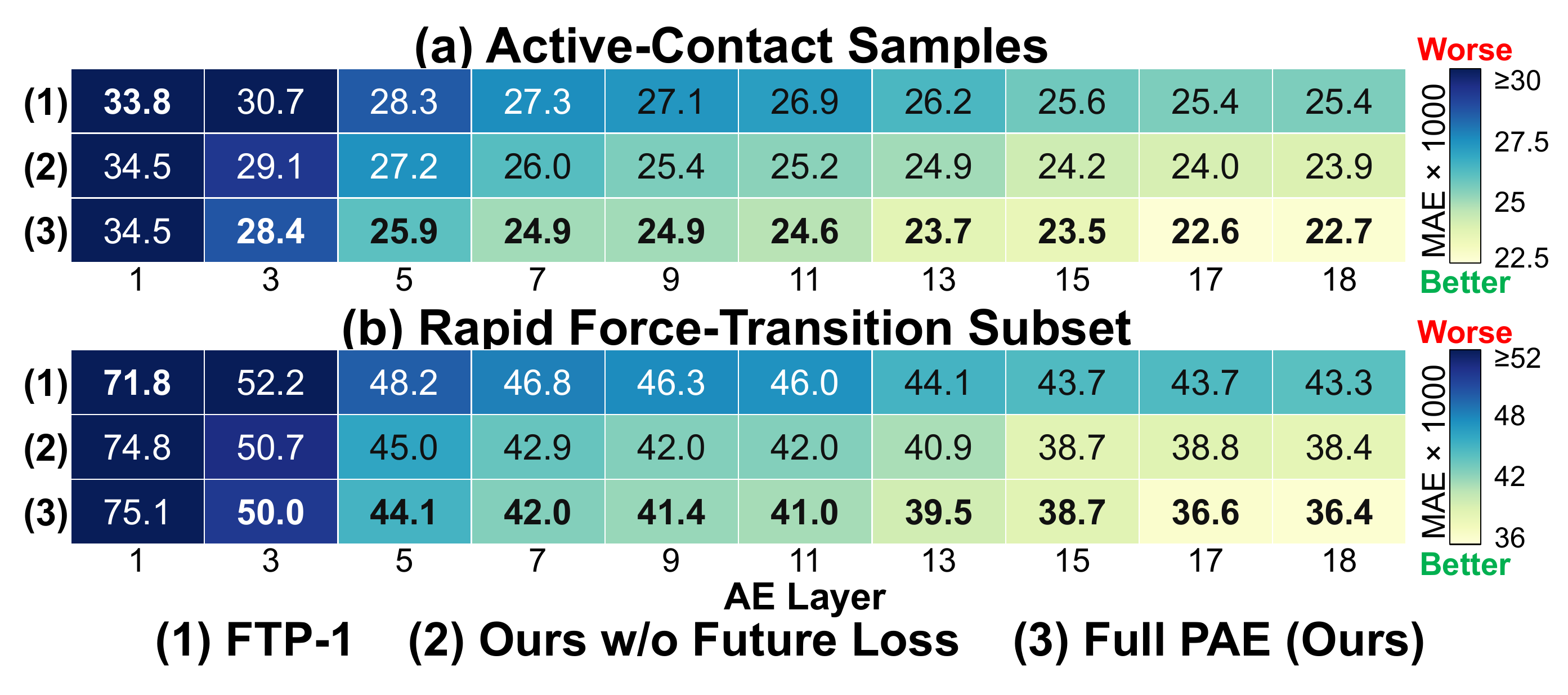}
\caption{Layer-wise linear probing of future normal-force changes from AE action representations on UniVTAC (MAE $\times 10^3$ $\downarrow$). \textbf{(a)} Active-contact samples across all in-contact frames; \textbf{(b)} High force-change subset capturing rapid contact transitions.}
\label{fig:layer_probing}
\end{figure}

\noindent\textbf{Do action tokens encode future contact evolution?}
To verify whether PAE injects future contact information into action generation, we perform layer-wise linear probing on AE action-token representations to predict future normal-force changes. As shown in Fig.~\ref{fig:layer_probing}, compared with FTP-1 and the variant without future supervision (Ours w/o Future Loss), Full PAE consistently achieves the lowest prediction errors across mid-to-deep layers, demonstrating more robust control capabilities in contact-rich tasks.

\begin{figure*}[t]
    \centering
    \includegraphics[width=\linewidth]{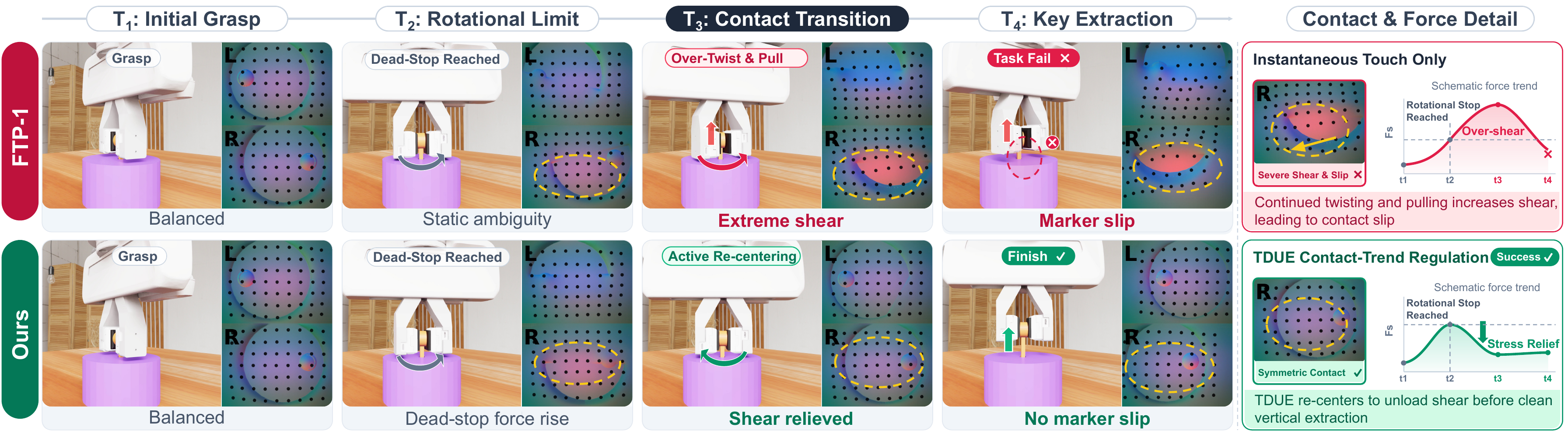}
    \caption{\textbf{Qualitative comparison on the Pull-out Key task.} The task requires grasping the key ($T_1$), rotating it to the mechanical stop ($T_2$), re-centering to relieve torsional shear stress ($T_3$), and vertically extracting it ($T_4$). Relying only on instantaneous touch, FTP-1 suffers from static ambiguity at $T_2$ and continues twisting while pulling ($T_3$), causing extreme shear and gripper slip ($T_4$).}
    \label{fig:pull_out_key}
\end{figure*}

\subsection{Understanding Tactile Dynamics Modeling}
\begin{figure}[h]
    \centering
    \includegraphics[width=\linewidth]{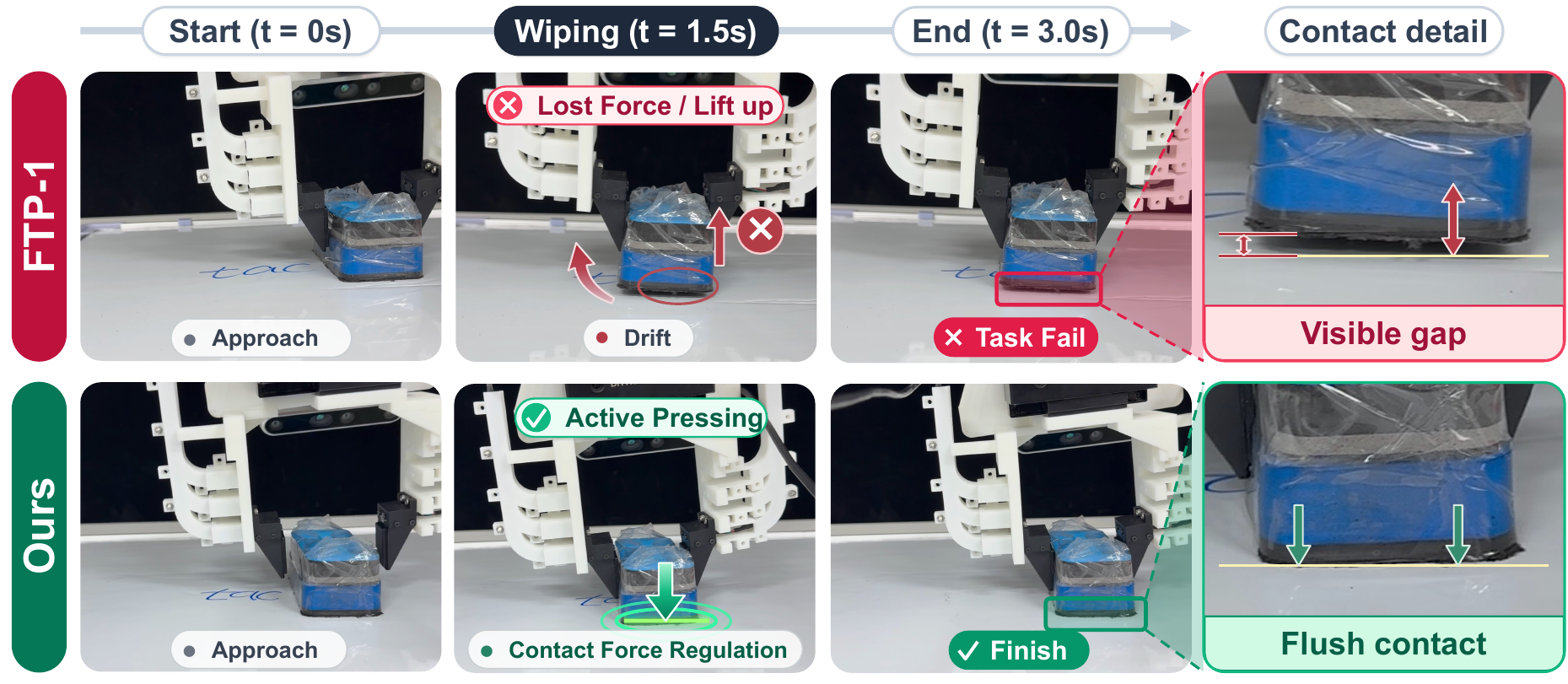}
    \caption{\textbf{Qualitative comparison on the Wipe Board task.} During horizontal wiping, FTP-1 loses downward force and drifts upward, leaving a visible gap and failing. In contrast, \text{EvoTac-VLA} tracks force trends via TDUE to actively regulate pressing force, maintaining flush contact to cleanly erase markings.}
    \label{fig:contact}
\end{figure}

\noindent\textbf{Dedicated history modeling and force-aware supervision.}
As shown in Table~\ref{tab:tdue_integration}, directly feeding historical tactile sequences into the Tactile Expert yields only a 73.00\% overall success rate, whereas decoupling history modeling into a dedicated branch (w/o force predict) reaches 76.67\% by preventing temporal sequences from interfering with instantaneous contact encoding. Supervising this branch with absolute 3D forces (abs force only) or force variations (delta force only) further raises success rates to 77.83\% and 79.33\%, where the advantage of $\Delta F$ over $F$ highlights the importance of explicit force derivatives in capturing contact transitions. Combining both objectives in our full TDUE achieves 83.50\% overall and 83.00\% on non-lifting tasks, outperforming the shared Tactile Expert by 10.50 pp and the unsupervised branch by 6.83 pp. This confirms that coupling load magnitudes $F$ with directional force trends $\Delta F$ effectively extracts physically grounded contact dynamics.

\begin{table}[ht]
    \centering
    \caption{Comparison of tactile-history integration strategies.}
    \label{tab:tdue_integration}
    \small
    \setlength{\tabcolsep}{5pt}
    \renewcommand{\arraystretch}{1}
    \begin{tabular}{
    @{}
    >{\columncolor{white}[0pt][\tabcolsep]}c
    c
    >{\columncolor{white}[\tabcolsep][0pt]}c
    @{}
}
        \toprule
        \makecell{History integration} & \makecell{Avg.} & \makecell{Avg. w/o Lift} \\
        \midrule
        Tactile expert      & 73.00 & 76.50 \\
        w/o force predict   & 76.67 & 77.00 \\
        abs force only      & 77.83 & 77.50 \\
        delta force only      & 79.33 & 78.50 \\
        
        \rowcolor{oursblue}
        \textbf{TDUE (ours)}         & \textbf{83.50 }& \textbf{83.00}\\
        \bottomrule
    \end{tabular}
\end{table}


\noindent\textbf{Can TDUE disambiguate ongoing contact trends?}
To test whether TDUE resolves static contact ambiguity on held-out episodes, we probe tactile representations to classify contact force trends (increasing, maintained, or decreasing), reporting both three-class balanced accuracy (BA) and increase/decrease recall on a force-matched subset with similar instantaneous force magnitudes (Table~\ref{tab:contact_trend}). On the force-matched subset, Current Tac (48.1\%) and History Mean (50.1\%) perform near random chance, confirming that static frames or naive temporal pooling cannot capture force directions. Conversely, our full TDUE (76.9\%) substantially outperforms History Concat (64.4\%) and TDUE w/o Force (57.2\%), demonstrating that dedicated temporal modeling with $(F, \Delta F)$ supervision effectively disambiguates ongoing contact trends. This capability is also evident in the real-world Wipe Board task (Fig.~\ref{fig:contact}). While FTP-1 loses downward force and drifts upward, leaving a visible gap, EvoTac-VLA uses TDUE to track ongoing force trends, regulate pressing force, and maintain flush contact with the board.

\begin{table}[h]
    \centering
    \caption{Contact-trend decoding across six UniVTAC tasks.
    Values are scores [95\% episode-bootstrap CI],
    averaged equally across tasks and tactile pads.}
    \label{tab:contact_trend}

    \small
    \setlength{\tabcolsep}{3pt}
    \renewcommand{\arraystretch}{1}

    \begin{tabular}{
    @{}
    >{\columncolor{white}[0pt][\tabcolsep]}l
    c
    >{\columncolor{white}[\tabcolsep][0pt]}c
    @{}
}
        \toprule
        Representation
        & Three-class BA$\uparrow$
        & Force-matched Recall $\uparrow$ \\
        \midrule
        Current Tac
        & 54.1 [52.5,55.5]
        & 48.1 [44.6,51.6] \\
        History Mean
        & 54.0 [52.3,55.5]
        & 50.1 [46.8,53.3] \\
        History Concat
        & 65.6 [64.0,66.9]
        & 64.4 [61.6,67.2] \\
        TDUE w/o Force
        & 61.4 [59.9,62.8]
        & 57.2 [54.1,60.3] \\
        \rowcolor{oursblue}
        \textbf{TDUE (Full)}
        & \textbf{78.6 [77.4,79.6]} 
        & \textbf{76.9 [74.7,79.0]}  \\
        \bottomrule
    \end{tabular}
\end{table}

As shown in Fig.~\ref{fig:pull_out_key}, the Pull-out task illustrates how TDUE resolves historical contact ambiguity. Upon rotating the key to the mechanical stop ($T_2$), a single tactile frame suffers from \textit{static ambiguity}, as instantaneous deformation alone cannot distinguish ongoing rotation from the sharp shear-force surge at the rotational limit. Consequently, FTP-1 misses the phase boundary and continues twisting while pulling ($T_3$), causing extreme shear and gripper slip ($T_4$). In contrast, by encoding tactile history under $(F, \Delta F)$ supervision, TDUE detects the dead-stop force rise at $T_2$ and actively re-centers at $T_3$ to unload shear stress before clean vertical extraction ($T_4$).
\section{Conclusion}
We presented \textbf{EvoTac-VLA} to model contact-rich manipulation within a unified Interaction Evolution Space. By coupling in-expert visuotactile foresight in PAE with force-supervised tactile history in TDUE, EvoTac-VLA achieves state-of-the-art performance across two simulation benchmarks and five real-world tasks.

{
    \small
    \bibliographystyle{ieeenat_fullname}
    \bibliography{main}

@article{Lemon08,
author = {Roger N. Lemon},
title = {Descending pathways in motor control},
journal = {Annual Review of Neuroscience},
volume = 31,
number = 1,
pages = {195--218},
year = 2008
}

@article{Pruszynski11,
author = {J. Andrew Pruszynski and Isaac Kurtzer and Joseph Y. Nashed and Mohsen Omrani and Brenda Brouwer and Stephen H. Scott},
title = {Primary motor cortex underlies multi-joint integration for fast feedback control},
journal = {Nature},
volume = 478,
number = 7369,
pages = {387--390},
year = 2011
}

@article{Wolpert11,
author = {Daniel M. Wolpert and J{\"o}rn Diedrichsen and J. Randall Flanagan},
title = {Principles of sensorimotor learning},
journal = {Nature Reviews Neuroscience},
volume = 12,
number = 12,
pages = {739--751},
year = 2011
}

@article{Johansson09,
author = {Roland S. Johansson and J. Randall Flanagan},
title = {Coding and use of tactile signals from the fingertips in object manipulation tasks},
journal = {Nature Reviews Neuroscience},
volume = 10,
number = 5,
pages = {345--359},
year = 2009
}

@article{tactilevla,
author = {Jialei Huang and Shuo Wang and Fanqi Lin and Yihang Hu and Chuan Wen and Yang Gao},
title = {{Tactile-VLA}: Unlocking Vision-Language-Action Model's Physical Knowledge for Tactile Generalization},
journal = {arXiv preprint arXiv:2507.09160},
year = 2025
}

@article{ftp1,
author = {Chengbo Yuan and Zicheng Zhang and Mingjie Zhou and Wendi Chen and Yi Wang and Zhuoyang Liu and Dantong Niu and Shuo Wang and Hui Zhang and Wenkang Zhang and Yingdong Hu and Yuanqing Gong and Wanli Xing and Chuan Wen and Cewu Lu and Kaifeng Zhang and Yang Gao},
title = {{FTP-1}: A Generalist Foundation Tactile Policy Across Tactile Sensors for Contact-Rich Manipulation},
journal = {arXiv preprint arXiv:2606.13102},
year = 2026
}

@article{Miller01,
author = {Earl K. Miller and Jonathan D. Cohen},
title = {An integrative theory of prefrontal cortex function},
journal = {Annual Review of Neuroscience},
volume = 24,
number = 1,
pages = {167--202},
year = 2001
}

@article{simpletouch,
author = {Chen Yang and Linzhe Shi and Changjie Wu and Hang Zhang and Ronghan Chen and Lingjun Zhang and Xu Hu and Mu Xu and Jiansheng Fan and Chen Wang},
title = {{SimpleTouch}: Can Vision-Language-Action Models Master Contact-Rich Manipulation Without Tactile Policy Pretraining?},
journal = {arXiv preprint arXiv:2610.02784},
year = 2026
}

@article{tacwam,
  author  = {Jin, Lei and Ma, Yiding and Zhang, Xin and Gao, Chen and Wu, Wei and Li, Yong},
  title   = {{TacWAM}: Anchor-Guided World Action Model with Mechanics-Aware Tactile Prediction},
  journal = {arXiv preprint arXiv:2607.28391},
  year    = {2026}
}

@article{ltp,
author = {Ruilin Chen and Jingkai Jia and Tong Yang and Xinyu Zhou and Qiao Sun and Jiangwei Zhong and Shizeng Zhang and Nuo Chen and Bailin He and Wei Li and others},
title = {Representation-Aligned Tactile Grounding for Contact-Rich Robotic Manipulation},
journal = {arXiv preprint arXiv:2607.14609},
year = 2026
}

@article{tau26,
  author  = {Cheng, Ning and Xu, Jinan and Li, Wanlin and Chen, Yangzhi and Gao, Jing and Wang, Yiqun and Peng, Kelan and Han, Wenjuan},
  title   = {{$\tau$}: Learning Touch-Augmented Vision-Language-Action Models from Future Visual Supervision},
  journal = {arXiv preprint arXiv:2607.24485},
  year    = {2026}
}

@inproceedings{3dvitac,
  title = {{3D-ViTac}: Learning Fine-Grained Manipulation with Visuo-Tactile Sensing},
  author = {Huang, Binghao and Wang, Yixuan and Yang, Xinyi and
            Luo, Yiyue and Li, Yunzhu},
  booktitle = {Proceedings of the 8th Conference on Robot Learning},
  series = {Proceedings of Machine Learning Research},
  volume = {270},
  pages = {2557--2578},
  publisher = {PMLR},
  year = {2025}
}

@article{rdp,
author = {Han Xue and Jieji Ren and Wendi Chen and Gu Zhang and Yuan Fang and Guoying Gu and Huazhe Xu and Cewu Lu},
title = {Reactive Diffusion Policy: Slow-Fast Visual-Tactile Policy Learning for Contact-Rich Manipulation},
journal = {arXiv preprint arXiv:2503.02881},
year = 2025
}

@article{vlatouch,
author = {Jianxin Bi and Kevin Yuchen Ma and Ce Hao and Mike Zheng Shou and Harold Soh},
title = {{VLA-Touch}: Enhancing Vision-Language-Action Models with Dual-Level Tactile Feedback},
journal = {arXiv preprint arXiv:2507.17294},
year = 2025
}

@article{omnivtla,
  title = {{OmniVTLA}: Vision-Tactile-Language-Action Models with Semantic-Aligned Tactile Sensing},
  author = {Cheng, Zhengxue and Zhang, Yiqian and Tang, Anni and
            Wang, Keyu and Zhang, Wenkang and Li, Haoyu and
            Zhang, Hengdi and Song, Li},
  journal = {IEEE Robotics and Automation Letters},
  year = {2026},
  doi = {10.1109/LRA.2026.3710060}
}

@article{tacvla,
author = {Kaidi Zhang and Heng Zhang and Zhengtong Xu and Zhiyuan Zhang and Md Rakibul Islam Prince and Xiang Li and Xiaojing Han and Yuhao Zhou and Arash Ajoudani and Yu She},
title = {{TacVLA}: Contact-Aware Tactile Fusion for Robust Vision-Language-Action Manipulation},
journal = {arXiv preprint arXiv:2603.12665},
year = 2026
}

@article{tafvla,
author = {Yuzhe Huang and Pei Lin and Wanlin Li and Daohan Li and Jiajun Li and Jiaming Jiang and Chenxi Xiao and Ziyuan Jiao},
title = {{TaF-VLA}: Tactile-Force Alignment in Vision-Language-Action Models for Force-aware Manipulation},
journal = {arXiv preprint arXiv:2601.20321},
year = 2026
}

@article{vitacformer,
author = {Liang Heng and Haoran Geng and Kaifeng Zhang and Pieter Abbeel and Jitendra Malik},
title = {{ViTacFormer}: Learning Cross-Modal Representation for Visuo-Tactile Dexterous Manipulation},
journal = {arXiv preprint arXiv:2506.15953},
year = 2025
}

@article{vtam,
author = {Haoran Yuan and Weigang Yi and Zhenyu Zhang and Wendi Chen and Yuchen Mo and Jiashi Yin and Xinzhuo Li and Yue Luo and Jialin Li and Xiangyu Zeng and Chuan Wen and Cewu Lu and Katherine Driggs-Campbell and Ismini Lourentzou},
title = {{VTAM}: Efficient Visuo-Tactile World-Action Models for Contact-Rich Manipulation without Tactile Pretraining},
journal = {arXiv preprint arXiv:2603.23481},
year = 2026
}

@article{omnivta,
  title = {{OmniVTA}: Visuo-Tactile World Modeling for Contact-Rich Robotic Manipulation},
  author = {Zheng, Yuhang and Gu, Songen and Zheng, Yupeng and
            Li, Weize and Zang, Yujie and Tian, Shuai and
            Li, Xiang and Hao, Ce and Gao, Chen and Liu, Si and
            Li, Haoran and Chen, Yilun and Yan, Shuicheng and
            Ding, Wenchao},
  journal = {arXiv preprint arXiv:2603.19201},
  year = {2026},
  url = {https://arxiv.org/abs/2603.19201v3}
}

@article{n0twam,
author = {{NeoteAI Team} and {Fudan TEAI Team}},
title = {{$N_0$-TWAM}: Scaling Tactile-Native World-Action Model for Contact-Rich Manipulation},
journal = {arXiv preprint arXiv:2607.23783},
year = 2026
}

@article{tacforesight,
author = {Yujie Zang and Yuhang Zheng and Xian Nie and Yupeng Zheng and Shuai Tian and Songen Gu and Chen Gao and Zining Wang and Shuicheng Yan and Wenchao Ding},
title = {{TacForeSight}: Force-Guided Tactile World Model for Contact-Rich Manipulation},
journal = {arXiv preprint arXiv:2606.11184},
year = 2026
}

@article{n0vtla,
author = {{NeoteAI Team} and {Fudan TEAI Team}},
title = {{$N_0$-VTLA}: Scaling Vision-Tactile-Language-Action Model with Latent Tactile Tokens},
journal = {arXiv preprint arXiv:2607.23782},
year = 2026
}

@article{tacdynwam,
author = {Enyi Wang and Mingxin Wang and Quan Shi and Hetian Guo and Hongyu Wang and Xi Wang and Bin Qian and Yupeng Zheng and Wenxuan Song and Houde Liu and Yong Xu and Cheng Chi and Wenchao Ding and Yilun Chen and Yan Wang},
title = {{TacDyn-WAM}: Learning Implicit Tactile Dynamics in a Heterogeneous Visuo-Tactile World Action Model},
journal = {arXiv preprint arXiv:2610.00638},
year = 2026
}

@article{contactworld,
author = {Zhiyuan Zhang and Pokuang Zhou and Kaidi Zhang and Adeesh Desai and Temitope Amosa and Davood Soleymanzadeh and Jiuzhou Lei and Yuhao Zhou and Minghui Zheng and Yu She},
title = {{ContactWorld}: What Representations Matter for Vision-Tactile Latent World Models in Contact-Rich Manipulation},
journal = {arXiv preprint arXiv:2606.13877},
year = 2026
}

@article{univtac,
author = {Baijun Chen and Weijie Wan and Tianxing Chen and Xianda Guo and Congsheng Xu and Yuanyang Qi and Haojie Zhang and Longyan Wu and Tianling Xu and Zixuan Li and Yizhe Wu and Rui Li and Xiaokang Yang and Ping Luo and Wei Sui and Yao Mu},
title = {{UniVTAC}: A Unified Simulation Platform for Visuo-Tactile Manipulation Data Generation, Learning, and Benchmarking},
journal = {arXiv preprint arXiv:2602.10093},
year = 2026
}

@article{Warren06,
author = {William H. Warren},
title = {The dynamics of perception and action},
journal = {Psychological Review},
volume = 113,
number = 2,
pages = {358--389},
year = 2006
}

@article{Hommel01,
author = {Bernhard Hommel and Jochen M{\"u}sseler and Gisa Aschersleben and Wolfgang Prinz},
title = {The Theory of Event Coding ({TEC}): a framework for perception and action planning},
journal = {Behavioral and Brain Sciences},
volume = 24,
number = 5,
pages = {849--878},
year = 2001
}

@article{Flanagan06,
author = {J. Randall Flanagan and Miles C. Bowman and Roland S. Johansson},
title = {Control strategies in object manipulation tasks},
journal = {Current Opinion in Neurobiology},
volume = 16,
number = 6,
pages = {650--659},
year = 2006
}

@article{Cisek10,
author = {Paul Cisek and John F. Kalaska},
title = {Neural mechanisms for interacting with a world full of action choices},
journal = {Annual Review of Neuroscience},
volume = 33,
number = 1,
pages = {269--298},
year = 2010
}

@article{dreamtacvla,
author = {Guo Ye and Zexi Zhang and Xu Zhao and Shang Wu and Haoran Lu and Shihan Lu and Han Liu},
title = {Learning to Feel the Future: {DreamTacVLA} for Contact-Rich Manipulation},
journal = {arXiv preprint arXiv:2512.23864},
year = 2025
}

@article{openvitac,
author = {Yifan Wu and Qin Li and Nan Min and Guojin Zhong and Haoyu Zhao and Zhiyuan Li and Houze Xu and Shengqi Xu and Xingyao Lin and Zijie Diao and Zhaoxiang Liu and Shiguo Lian and Shunlin Lu and Shihao Zhao and Ziyi Ye and Zuxuan Wu and Yu-Gang Jiang},
title = {{OpenViTac}: Learning and Benchmarking Visuo-Tactile Policies in a Unified Sim-and-Real Framework},
journal = {arXiv preprint arXiv:2610.10384},
year = 2026
}

@article{vjepa2,
  title = {{V-JEPA 2}: Self-Supervised Video Models Enable Understanding, Prediction and Planning},
  author = {Assran, Mido and Bardes, Adrien and Fan, David and
            Garrido, Quentin and Howes, Russell and Komeili, Mojtaba and
            Muckley, Matthew and Rizvi, Ammar and Roberts, Claire and
            Sinha, Koustuv and Zholus, Artem and Arnaud, Sergio and
            Gejji, Abha and Martin, Ada and Hogan, Francois Robert and
            Dugas, Daniel and Bojanowski, Piotr and Khalidov, Vasil and
            Labatut, Patrick and Massa, Francisco and Szafraniec, Marc and
            Krishnakumar, Kapil and Li, Yong and Ma, Xiaodong and
            Chandar, Sarath and Meier, Franziska and LeCun, Yann and
            Rabbat, Michael and Ballas, Nicolas},
  journal = {arXiv preprint arXiv:2506.09985},
  year = {2025}
}

@inproceedings{Anytouch2,
  title = {{AnyTouch 2}: General Optical Tactile Representation Learning for Dynamic Tactile Perception},
  author = {Feng, Ruoxuan and Zhou, Yuxuan and Mei, Siyu and
            Zhou, Dongzhan and Wang, Pengwei and Cui, Shaowei and
            Fang, Bin and Yao, Guocai and Hu, Di},
  booktitle = {International Conference on Learning Representations},
  year = {2026}
}

@article{trex,
author = {Dantong Niu and Zhuoyang Liu and Zekai Wang and Boning Shao and Zhao-Heng Yin and Anirudh Pai and Yuvan Sharma and Stefano Saravalle and Ruijie Zheng and Jing Wang and Ryan Punamiya and Mengda Xu and Yuqi Xie and Yunfan Jiang and Letian Fu and Konstantinos Kallidromitis and Matteo Gioia and Junyi Zhang and Jiaxin Ge and Haiwen Feng and Fabio Galasso and Wei Zhan and David M. Chan and Yutong Bai and Roei Herzig and Jiahui Lei and Fei-Fei Li and Ken Goldberg and Jitendra Malik and Pieter Abbeel and Yuke Zhu and Danfei Xu and Jim (Linxi) Fan and Trevor Darrell},
title = {{T-Rex}: Tactile-Reactive Dexterous Manipulation},
journal = {arXiv preprint arXiv:2606.17055},
year = 2026
}

@inproceedings{sparsh,
  title = {{Sparsh}: Self-Supervised Touch Representations for Vision-Based Tactile Sensing},
  author = {Higuera, Carolina and Sharma, Akash and
            Bodduluri, Chaithanya Krishna and Fan, Taosha and
            Lancaster, Patrick and Kalakrishnan, Mrinal and
            Kaess, Michael and Boots, Byron and Lambeta, Mike and
            Wu, Tingfan and Mukadam, Mustafa},
  booktitle = {Proceedings of the 8th Conference on Robot Learning},
  series = {Proceedings of Machine Learning Research},
  volume = {270},
  pages = {885--915},
  publisher = {PMLR},
  year = {2025}
}

@article{lingbottouch,
author = {Bing Han and Yichuan Peng and Haoyu Dong and Yuanmeng Hu and Yongyi Jia and Fangjing Wang and Kecheng Zheng and Yiming Zhang and Yanhong Zeng and Xiaoqing Zhang and others},
title = {Learning heterogeneous tactile representation for general dexterous manipulation},
journal = {arXiv preprint arXiv:2611.12806},
year = 2026
}

@article{ttp,
author = {Chi Zhang and Penglin Cai and Ziheng Xi and Haoqi Yuan and Hao Luo and Wanpeng Zhang and Sipeng Zheng and Chaoyi Xu and Zongqing Lu},
title = {Human-centric transferable tactile pre-training for dexterous robotic manipulation},
journal = {arXiv preprint arXiv:2607.01067},
year = 2026
}

@article{tacforcing,
author = {Jianbo Zhou and Boyuan Zhao and Yuzheng Zhang and Yiyang Chen and Wenxin Chen and Qiuyue Li and Xiangyang Gu and Yuhan Cao and Xiao Xia and Yi Yang and others},
title = {{TacForcing}: Streaming action generation with execution-time tactile feedback},
journal = {arXiv preprint arXiv:2608.25798},
year = 2026
}

@article{tacmamba,
author = {Zhenan Wang and Yanzhe Wang and Meixuan Ren and Peng Li and Yang Liu and Yifei Nie and Limin Long and Yun Ye and Xiaofeng Wang and Zhen Zhu and others},
title = {{TacMamba}: A tactile history compression adapter bridging fast reflexes and slow {VLA} reasoning},
journal = {arXiv preprint arXiv:2603.01700},
year = 2026
}

@inproceedings{george2025vital,
author = {Abraham George and Selam Gano and Pranav Katragadda and Amir Barati Farimani},
title = {{VITal} Pretraining: Visuo-Tactile Pretraining for Tactile and Non-Tactile Manipulation Policies},
booktitle = {2025 IEEE International Conference on Robotics and Automation (ICRA)},
pages = {258--264},
year = 2025,
organization = {IEEE}
}

@article{pi05,
author = {{Physical Intelligence} and Kevin Black and Noah Brown and James Darpinian and Karan Dhabalia and Danny Driess and Adnan Esmail and Michael Equi and Chelsea Finn and Niccolo Fusai and others},
title = {{$\pi_{0.5}$}: A Vision-Language-Action Model with Open-World Generalization},
journal = {arXiv preprint arXiv:2504.16054},
year = 2025
}

@article{tf-steering,
author = {Yiming Chen and Xiaofei Wei and Chun Gu and Wei Xiao and Peidong Liu and Li Zhang},
title = {{$TF^{2}$-Steering}: Action Refinement with Tactile Forecasts and Feedback via Velocity-Field Steering},
journal = {arXiv preprint arXiv:2611.01483},
year = 2026
}

@article{fastwam,
author = {Tianyuan Yuan and Zibin Dong and Yicheng Liu and Hang Zhao},
title = {{Fast-WAM}: Do World Action Models Need Test-Time Future Imagination?},
journal = {arXiv preprint arXiv:2603.16666},
year = 2026
}

@article{lingbot-va,
author = {Lin Li and Qihang Zhang and Yiming Luo and Shuai Yang and Ruilin Wang and Fei Han and Mingrui Yu and Zelin Gao and Nan Xue and Xing Zhu and others},
title = {Causal World Modeling for Robot Control},
journal = {arXiv preprint arXiv:2601.21998},
year = 2026
}

@article{act,
author = {Tony Z. Zhao and Vikash Kumar and Sergey Levine and Chelsea Finn},
title = {Learning Fine-Grained Bimanual Manipulation with Low-Cost Hardware},
journal = {arXiv preprint arXiv:2304.13705},
year = 2023
}
}


 \end{document}